\documentclass[conference]{IEEEtran}
\usepackage{times}
\usepackage[numbers,sort&compress]{natbib}
\usepackage[bookmarks=true,colorlinks=true,citecolor=blue!55!black,linkcolor=blue!55!black,urlcolor=blue!55!black]{hyperref}
\usepackage{amsmath,amssymb}
\usepackage{graphicx}
\usepackage{booktabs}
\usepackage{xcolor}

\newcommand{\Gt}{\mathcal{G}_t}
\newcommand{\Dhat}{\hat{\Delta}}
\newcommand{\F}{\mathcal{F}}
\newcommand{\method}{GraphGit}

\begin{document}

\title{GraphGit: A Robotic Manipulation System with Scene-Graph Memory and Checkable World Modeling}

\author{
\IEEEauthorblockN{Xin Long\IEEEauthorrefmark{1}, Yue Cao\IEEEauthorrefmark{2}, Ziyue Zhang\IEEEauthorrefmark{3}, Guanqiu Guo\IEEEauthorrefmark{1}, Chuan Yan\IEEEauthorrefmark{1}, Haojia Gao\IEEEauthorrefmark{1}, \\
Zhuo Zou\IEEEauthorrefmark{2}, Xueqian Wang\IEEEauthorrefmark{1}, Bokui Chen\IEEEauthorrefmark{1}}
\IEEEauthorblockA{\IEEEauthorrefmark{1}Tsinghua University, China\\
\IEEEauthorrefmark{2}Fudan University, China\\
\IEEEauthorrefmark{3}Harbin Institute of Technology, China}
}

\maketitle

\begin{abstract}
Many manipulation tasks depend on things the robot can no longer see, such as how many blocks are already inside an opaque bin, which cube was highlighted a moment ago, or whether an object was moved by the robot or by a person.
Vision-language-action policies act on what is currently in view and fail once the view no longer tells the whole story, and existing memories kept as text, keyframes, or predicted images make it hard to tell whether the next step has actually been completed.
We present GraphGit, a manipulation system that remembers the scene as a versioned scene graph, in which every change is recorded as a typed commit together with the agent that caused it.
A world model reads this history and predicts the next change the task requires.
The prediction is turned into a grounded subgoal for a vision-language-action executor, and because it is written in the same form as the graph's own records, the system confirms its completion by comparing it with later observations instead of training a separate verifier.
In simulation on the memory tasks of the RoboMME benchmark and on a real Piper X arm, GraphGit clearly outperforms a memoryless $\pi_{0.5}$ policy in counting, object permanence, and telling the robot's own actions from a person's, and the full history of changes proves far more useful than a snapshot of the current graph.
These results suggest that recording what has changed, rather than only what currently is, gives robots a memory that is both useful for planning and directly checkable.
\end{abstract}

\section{Introduction}

Consider a robot asked to place exactly three green cubes into an opaque bin.
After the second cube drops inside, the camera image looks the same as it did after the first, and nothing in the current view tells the robot how many cubes are still needed.
That information lives in the history of what has changed.
The same bottleneck appears when a robot must follow an occluded object after two containers are swapped, recall a briefly highlighted target, or tell apart objects it moved itself from objects moved by a person.
Vision-language-action policies such as $\pi_{0.5}$~\cite{black2025pi05} provide strong low-level skills, yet they act on a short observation window and fail once the current view becomes ambiguous.
They lack a structured record of the task history, a way to decide what must change next, and a way to confirm that the change has happened.

A common remedy is a hierarchical agent in which a high-level module reads the history and issues subgoals to a low-level policy~\cite{ahn2022saycan,huang2022innermonologue,belkhale2024rth,shi2025hirobot,sridhar2025memer}.
The open question is what the agent should remember and in what form it should state the next subgoal.
Free-form language becomes ambiguous when similar objects or swapped containers are present and drifts over long horizons.
Keyframe memories~\cite{sridhar2025memer,fang2025sam2act} keep visual detail but carry no explicit object identity or relational state.
Image and video subgoals, including those of world action models~\cite{black2024susie,du2023unipi,wang2026wam,zhang2026imagewam,yan2026deltawam}, tie the plan to particular appearances, and because predicted pixels do not share a typed space with later observations, checking whether a subgoal was reached needs yet another learned model.

A 4D scene graph addresses both problems, since it provides metric positions and persistent instance identities and separates relational state from pixel appearance.
We present \textbf{\method}, a robotic agent system with a task-conditioned world model.
Its scene-graph memory is a versioned 4D scene graph whose append-only commits are atomic, typed diffs, and every fact carries its causal author, either the robot or the environment, which includes a human.
The world model reads the graph and its commit history and predicts the next required diff together with its horizon.
A deterministic lexicon and a camera projection turn the diff into a grounded text subgoal for $\pi_{0.5}$, and when the predicted facts appear in a later commit, an exact set comparison records the progress.
The same scene-graph diffs record what has happened, specify what needs to happen next, and provide a common representation for checking the outcome of execution.

\begin{figure*}[t]
  \centering
  \includegraphics[width=\textwidth]{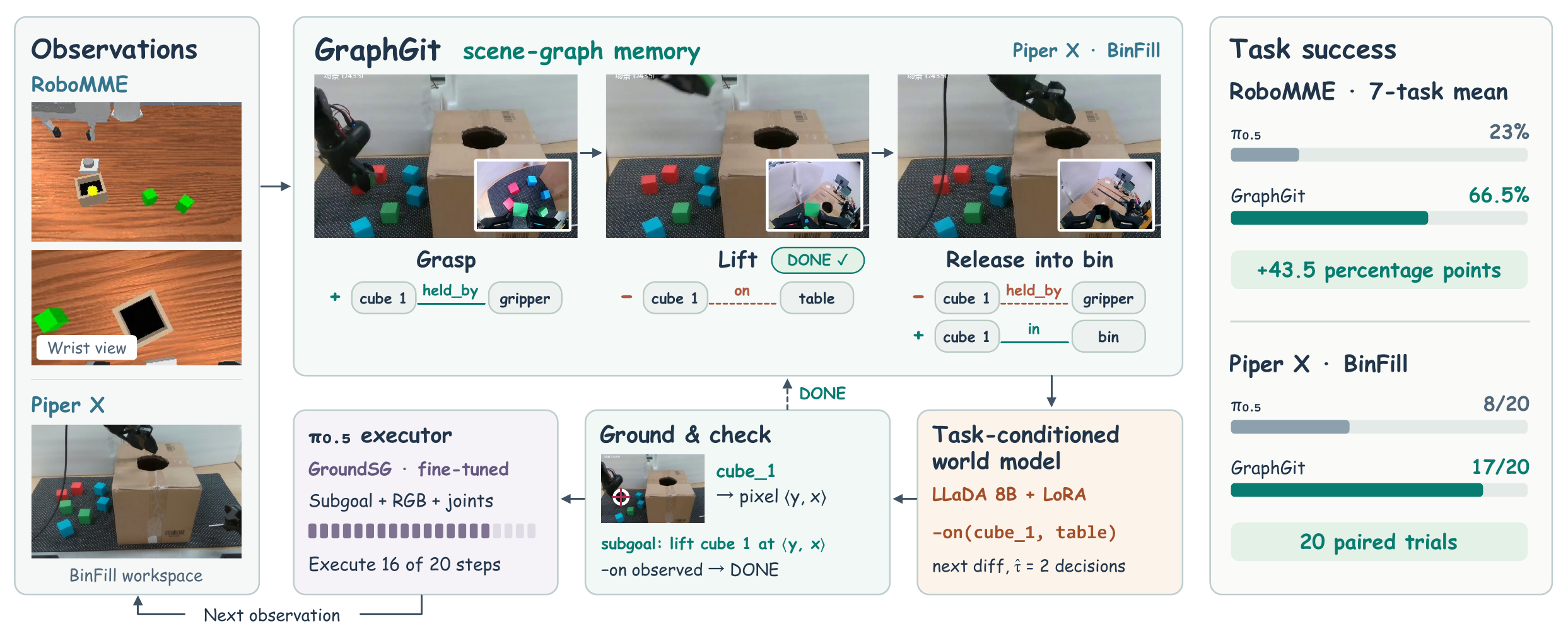}
  \caption{\textbf{Overview of \method.} GraphGit uses observed scene changes as memory, predicts the next required diff, and renders it as a grounded subgoal for $\pi_{0.5}$. The graph update after execution provides the evidence used to check progress. In the Piper X example, the grasp commits $+\mathrm{held\_by}$, the world model predicts $-\mathrm{on}(\mathrm{cube\_1}, \mathrm{table})$, the subgoal asks $\pi_{0.5}$ to lift the cube at its projected image location, and the step is marked \texttt{DONE} once the on edge closes. On RoboMME the subgoal drives the frozen GroundSG checkpoint, and on Piper X a $\pi_{0.5}$ executor fine-tuned on real demonstrations. The right panel reports the RoboMME seven-task mean with privileged graph updates and BinFill over 20 paired trials on Piper X.}
  \label{fig:overview}
\end{figure*}

In summary, this paper makes three contributions:
\begin{enumerate}
  \item \textbf{4D scene graphs as the world representation.} To our knowledge, GraphGit is the first world model for manipulation that represents the world as a 4D scene graph. Its versioned commits are atomic, typed, author-tagged diffs, so that events which are no longer visible remain explicit and queryable.
  \item \textbf{A checkable interface between prediction and execution.} A task-conditioned world model predicts the next required diff as an unordered set of facts with a masked-diffusion language model, a parameter-free renderer grounds it as a subgoal for an off-the-shelf executor, and an exact set comparison with later commits checks whether it was achieved.
  \item \textbf{Closed-loop evaluation.} On the seven non-video RoboMME tasks and three tasks on a real Piper X arm, the full change history substantially improves success over a graph snapshot and over memoryless $\pi_{0.5}$, and the commit log localizes execution stalls without a learned verifier.
\end{enumerate}

\section{Method}
\label{sec:method}
\begin{table*}[t]
  \centering
  \caption{Closed-loop success in percent on the seven non-video RoboMME tasks, with 150 test runs per task from episodes 0 to 49 and model seeds 7, 13, and 42, and the validation split run with seed 7. Rows marked $\dagger$ are reported by RoboMME~\cite{dai2026robomme} on the same tasks and success criterion, with means recomputed over these tasks. Other rows use the frozen GroundSG executor, or base $\pi_{0.5}$ in the first row, with privileged graph updates.}
  \label{tab:sim}
  \footnotesize
  \setlength{\tabcolsep}{4.2pt}
  \begin{tabular}{@{}lrrrrrrrrrr@{}}
    \toprule
    Method & BinFill & PickX & SwingX & StopCube & BtnUnm. & BtnUnmSwap & PickHL & Avg. & 95\% CI & Val \\
    \midrule
    $\pi_{0.5}$, no memory & 28.7 & 40.0 & 32.7 & 9.3 & 27.3 & 8.0 & 14.7 & 23.0 & 20.5--25.6 & 20.3 \\
    GroundSG + QwenVL$^\dagger$ & 52.0 & 92.7 & 7.3 & 0.0 & 24.0 & 14.0 & 15.1 & 29.3 & -- & -- \\
    FrameSamp + Modul$^\dagger$ & 39.6 & 87.3 & 92.0 & 42.0 & 25.1 & 18.2 & 22.9 & 46.7 & -- & -- \\
    MemER~\cite{sridhar2025memer}$^\dagger$ & 56.7 & 79.3 & 59.3 & 0.0 & 72.0 & 21.3 & 70.7 & 51.3 & -- & -- \\
    \midrule
    \textbf{\method{}} & \textbf{82.7} & \textbf{100.0} & 72.7 & 10.0 & \textbf{80.7} & \textbf{58.7} & 60.7 & \textbf{66.5} & 63.7--69.5 & \textbf{60.9} \\
    Oracle-subgoal reference, same executor & 83.3 & 100.0 & 99.3 & 43.3 & 96.0 & 86.7 & 54.7 & 80.5 & 78.0--82.8 & 82.0 \\
    \bottomrule
  \end{tabular}
\end{table*}


GraphGit makes one decision every 16 low-level control steps, so decision $t$ occurs at control step $s_t = 16t$.
At decision $t$ the robot receives a task $\ell$, front and wrist RGB images $o_t$, and the joint state $q_t$.
The executor $\pi(a_{[s_t,\, s_t+20)} \mid \ell, g_t, o_t, q_t)$ maps a grounded subgoal $g_t$, for example \texttt{pick up the highlighted cube at <112,87>, which is green}, to an action chunk over the control steps $[s_t, s_t+20)$, of which the first 16 are executed.
In simulation the executor is GroundSG, the $\pi_{0.5}$ checkpoint released with RoboMME and fine-tuned to follow subgoals that contain an image location~\cite{dai2026robomme}.
Choosing $g_t$ requires events absent from $o_t$, which GraphGit supplies through a memory, a world model, and a grounding and checking layer.

\subsection{Scene-Graph Memory}
\label{sec:method-graph}

The scene at decision $t$ is a 4D scene graph
\begin{equation}
  \Gt = (V_t, E_t), \quad
  v = (\mathrm{id}_v, c_v, \mathbf{a}_v, \mu_v, \Sigma_v, s_v) \in V_t,
  \label{eq:graph}
\end{equation}
with node set $V_t$ and edge set $E_t$.
Each node carries a persistent identifier $\mathrm{id}_v$ that is never reused, a category $c_v$, an attribute map $\mathbf{a}_v$ such as color, a Gaussian position with mean $\mu_v \in \mathbb{R}^3$ and covariance $\Sigma_v$, and a track state $s_v \in \{\mathrm{active}, \mathrm{occluded}, \mathrm{missing}, \mathrm{removed}\}$.
Each edge $e = (u \xrightarrow{r} w, [t_s, t_e))$ stores a relation $r \in \{\mathrm{on}, \mathrm{in}, \mathrm{near}, \mathrm{held\_by}\}$ and a validity interval that opens at $t_s$ with $t_e = \infty$ and is closed, not deleted, when the relation ceases.

GraphGit never overwrites state.
It keeps an ordered, append-only commit log $\mathcal{H}_t = (c_1, \dots, c_{k_t})$ of the $k_t$ commits made up to decision $t$,
\begin{equation}
  c_k = (t_k, \Delta_k), \qquad
  \Delta_k = \Delta_k^{\mathrm{robot}} \cup \Delta_k^{\mathrm{env}},
  \label{eq:commit}
\end{equation}
where each signed fact adds or closes an edge, adds or removes a node, or updates an attribute.
A fact is robot-authored when it involves the gripper or an object held within the last four decisions, and all other facts, such as a highlight or a person swapping two boxes, carry the $\mathrm{env}$ tag.
Snapshots cached every 10 commits make $\mathrm{checkout}$, $\mathrm{diff}$, and $\mathrm{log}$ constant-time.

\textbf{Transient events and serialization.}
Some transitions leave no net relational change, for instance a spring-loaded button that returns to rest.
A deterministic tracker logs a press when the button cap drops more than 4\,mm, a highlight when a highlight disk lies within 2.5\,cm of an object, a visit when a cube comes near a target, and a removal when an object leaves the scene, and updates the counters $n_{\mathrm{press}}$ and $n_{\mathrm{visit}}$ or the flag $\mathrm{was\_highlighted}$ in $\mathbf{a}_v$.
At each decision a serializer renders a text prompt $x_t$ with the task, one line per node, the active on, in, and held\_by relations, the 12 most recent diffs and events with their ages, and the record of realized diffs, \texttt{DONE}.
In the \emph{observable} view, contained objects keep their last seen position and nodes are named by order of first appearance, so simulator identifiers cannot reveal task roles.

\subsection{Task-Conditioned World Model}
\label{sec:method-head}

\textbf{Fact set and target.}
For a graph $\mathcal{G}$, the fact set $\F(\mathcal{G})$ contains the active held\_by, on, and in edges, where each object keeps only its most specific support, while positions and near relations are excluded.
The events pressed, removed, highlighted, and visit enter as event facts, and when a window contains no robot-authored state change, the motion facts over and above are added so that every target is nonempty.
Demonstrations are split into subgoal intervals $(t_0, t_1]$ where the reference subgoal changes, and each segment has the net signed change
\begin{equation}
\begin{aligned}
  \Delta^\star = {}& \{+f : f \in \F(\mathcal{G}_{t_1}) \setminus \F(\mathcal{G}_{t_0})\} \\
  &\cup \{-f : f \in \F(\mathcal{G}_{t_0}) \setminus \F(\mathcal{G}_{t_1})\} \cup \mathcal{E}_{(t_0, t_1]},
\end{aligned}
  \label{eq:target}
\end{equation}
where $\mathcal{E}_{(t_0, t_1]}$ holds the events logged in the window.
The label of decision $t$ is $y_t^\star = (\Delta_t^\star, \tau_t^\star)$, the earliest segment change not yet achieved at $t$ together with its horizon $\tau_t^\star = \min(t_c - t, 16)$ in decisions, where $t_c$ is the first decision at which all its facts hold, or $t_1$ otherwise.
The world model is therefore conditioned on the task and the history rather than on a candidate action, and it predicts the next change that the task requires, expressed in the same facts that the memory records.

\textbf{Serialization and decoding.}
The label is serialized into tokens $z_t^\star$ in a canonical order, with robot facts first, then by relation type, additions before deletions, and argument names, for example \texttt{+held\_by cube\_1 gripper ; -on cube\_1 table @2}, where environment facts carry the prefix \texttt{env} and a change without robot facts is written \texttt{wait}.
Since $\Delta_t^\star$ is a set, left-to-right decoding would impose an arbitrary order, so we use LLaDA~\cite{nie2025llada}, an 8B bidirectional masked-diffusion language model, adapted with low-rank adaptation, or LoRA~\cite{hu2022lora}, with parameters $\theta$ and trained on answer tokens only,
\begin{equation}
  \mathcal{L}(\theta) = -\mathbb{E}\!\left[
  \frac{1}{\gamma} \sum_{i \in \mathcal{M}_\gamma} \log p_\theta\big(z_{t,i}^\star \mid x_t, \tilde{z}_\gamma\big)
  \right],
  \label{eq:mdm}
\end{equation}
where $\gamma \sim \mathcal{U}(0,1)$, $\mathcal{M}_\gamma$ are the answer positions masked independently with probability $\gamma$, $\tilde{z}_\gamma$ is the masked answer, and the prompt is never masked.
Inference uses 16 steps of low-confidence remasking.
A prediction is an exact match when its parsed set of signed, author-tagged facts equals the label set, with the horizon scored separately.
For history ablations we also train an instruction-prediction variant on the same backbone that outputs a subgoal template and a target node.

\subsection{Grounded Subgoals and Progress Checking}
\label{sec:method-ground}

A deterministic lexicon $\mathcal{R}$ fitted to the demonstration templates maps the task and the predicted diff to a subgoal, and the target node is projected into the front camera,
\begin{equation}
  \lambda\,[x, y, 1]^\top = K\,[R \mid \mathbf{t}]\,[\mu_v^\top, 1]^\top, \quad
  g_t = \mathcal{R}\big(\ell, \Dhat_t, \langle y, x \rangle\big),
  \label{eq:proj}
\end{equation}
with intrinsics $K$, world-to-camera transform $[R \mid \mathbf{t}]$, depth $\lambda$, and pixel coordinates rounded in the $256 \times 256$ image and swapped into the row-first form $\langle y, x \rangle$ that GroundSG expects.
The location clause is dropped when the target leaves the image.
The renderer reproduces the reference subgoal for 98.8\% of validation decisions given the true diff, with a median reprojection error of 1.0 to 2.4 pixels, well within the $\pm 8$ pixel noise used to train GroundSG, so it drives the frozen checkpoint directly, and on the real robot we fine-tune $\pi_{0.5}$ with LoRA to follow the same subgoals.

\textbf{Checking progress.}
Let $t_{\mathrm{last}}$ be the decision of the last \texttt{DONE} update and $\Dhat^{\mathrm{robot}}$ the robot facts of a prediction.
The diff is achieved at decision $t$ when
\begin{equation}
  \Dhat^{\mathrm{robot}} \subseteq \F(\Gt) \;\wedge\; \Dhat^{\mathrm{robot}} \not\subseteq \F(\mathcal{G}_{t_{\mathrm{last}}}),
  \label{eq:done}
\end{equation}
where a deleted fact holds once its edge is closed and an event fact must be logged within $(t_{\mathrm{last}}, t]$.
For example, $-\mathrm{on}(\mathrm{cube\_1}, \mathrm{table})$ holds once that edge closes, and $+\mathrm{pressed}(\mathrm{button})$ holds once a press is logged after $t_{\mathrm{last}}$.
The check covers up to four predictions issued since $t_{\mathrm{last}}$, and BinFill treats cubes of one color as interchangeable.
An environment fact cannot name its object in advance, so it is \emph{confirmed} by a logged event with the same sign and relation, or \emph{expired} when the horizons predicted at the two latest decisions have run out, and a pure \texttt{wait} completes on expiry.
Each completed diff is appended to \texttt{DONE} and $t_{\mathrm{last}}$ moves to $t$, so an event cannot support two entries.
If the same diff is predicted repeatedly while \texttt{DONE} does not advance, the log names the change the executor failed to achieve.

\section{Hypotheses and Experimental Setup}
\label{sec:setup}

\textbf{H1}: with the world model, executor, and data fixed, a full-history prompt yields higher closed-loop success than a snapshot prompt.
\textbf{H2}: comparing predicted diffs with observed commits tracks progress and localizes stalls without a learned verifier.
\textbf{H3}: the full system transfers to physical counting, object permanence, and robot-versus-human attribution, outperforming fine-tuned $\pi_{0.5}$.

\textbf{Simulation.}
GraphGit does not yet ingest demonstration videos, so we use all seven RoboMME tasks without video input~\cite{dai2026robomme}: BinFill, PickXtimes, SwingXtimes, and StopCube for counting, ButtonUnmask and ButtonUnmaskSwap for permanence, and PickHighlight for reference.
Each task runs the official test episodes 0 to 49, whose identifiers fix the environment, with a 1,300-step limit and three model seeds, 7, 13, and 42, giving 150 runs per task, and the validation split is run once with seed 7.
Results use \emph{privileged} graph updates from simulator state unless marked observable.
We compare with memoryless $\pi_{0.5}$, with oracle subgoals on the same executor, and with MemER~\cite{sridhar2025memer}, GroundSG with a Qwen-VL subgoal generator, and FrameSamp with a modulation memory as reported by RoboMME on the same tasks, where MemER also drives GroundSG.
For H1, two instruction-prediction variants share one recipe and the same decision points.
The snapshot prompt has the task, time step, nodes without counters, and active relations, and the full-history prompt adds counters, highlight flags, the 12 latest diffs and events, and the 12 latest issued subgoals.
\textbf{Training.}
The world model attaches LoRA with rank 32 and scaling 64 to all linear layers of LLaDA 8B, 83.9M parameters, and trains on 15,718 decision points for three epochs at learning rate $10^{-4}$.
The instruction variants train on 15.5k decision points in 1.7 hours on one H100.
Inference takes 0.35 to 0.55 seconds per decision on a GPU shared with $\pi_{0.5}$.

\textbf{Real robot.}
A Piper X arm has a fixed RealSense D435i scene camera, calibrated to 4.3\,mm RMS, and a wrist fisheye camera.
Each task uses $\pi_{0.5}$ fine-tuned with LoRA for 10k steps on teleoperated demonstrations, and the baseline is $\pi_{0.5}$ fine-tuned on the same demonstrations with the task instruction alone.
\textbf{BinFill} succeeds when exactly $n \in \{1,2,3\}$ blocks of the target color, and no other block, end up in an opaque box.
\textbf{ButtonUnmask} succeeds when the robot lifts the one of three cups that hides the target cube.
In \textbf{UndoMine} the robot places block $X$ in one box, a person places $Y$ in the other and swaps the boxes in half of the trials, and success requires returning only $X$.
Paired trials share layout, color, and count, and the methods alternate in running first.

\textbf{Statistics.}
Simulation intervals bootstrap the 150 runs within each task and average over tasks.
Paired runs matched by seed, task, and episode use exact McNemar tests with Holm correction over the twelve test comparisons, and real-robot results use Wilson intervals and exact McNemar tests.

\section{Results}
\label{sec:results}

\subsection{Simulation and the Value of History, H1}
\label{sec:res-sim}

With privileged simulator graph updates, GraphGit reaches a mean success of 66.5\% over the seven tasks, against 23.0\% for $\pi_{0.5}$ without memory and 51.3\% for MemER, which is 83\% of the 80.5\% that the same executor reaches with oracle subgoals.
The gains concentrate where the next step depends on the past, with 82.7\% against 28.7\% on BinFill, where the log counts the cubes already in the bin, and 80.7\% against 27.3\% on ButtonUnmask, where the hidden cube keeps its identity in the graph.

With the same backbone, executor, and data, the full-history prompt succeeds in 64.7\% of test runs and the snapshot prompt in 33.0\%, with 381 against 49 discordant pairs, and the validation split repeats this at 60.9\% against 30.0\%.
The gap remains at 58.2\% against 33.0\% when only the history prompt is restricted to the observable view.Without the graph, success falls to 10.3\%, below $\pi_{0.5}$, because subgoals lose their image location.
Offline on 2,703 validation decisions, history raises template-and-node accuracy from 79.3\% to 90.8\%, an increase of 11.5 points with a 95\% interval of 9.4 to 13.6 points, which shows that history improves the decision itself and not only the stability of the rollout.
Predicting diffs instead of text costs nothing: diffs match the labels exactly on 92.9\% of validation decisions with a fact F1 of 94.4\%, against 11.0\% for copying the previous label at subgoal switches, and the closed-loop 66.5\% is indistinguishable from the 64.7\% of the instruction variant with $p = 0.27$, while every subgoal becomes checkable.

\subsection{Checking Progress and Localizing Stalls, H2}
\label{sec:res-check}

While the world model watches 2,513 decisions of held-out demonstration replays, the number of \texttt{DONE} entries from Eq.~\ref{eq:done} agrees with the offline labels on 97.5\% of decisions, counting environment facts closed by confirmation and by expiry together, and online predictions are exact on 90.5\% of them.
We call a failed episode a \emph{stall} when its last 10 decisions predict the same diff while \texttt{DONE} stays unchanged.
Stalls make up 29.2\% of GraphGit's closed-loop failures, and in each the log names the transition that was never achieved.
Replacing the privileged updater with a camera-only RGB-D front end keeps validation success at 51.7\% with identifier-free renderer masks, and a learned RGB-D U-Net segmenter lowers it by 4.9 points to 46.9\%, with a 95\% interval of $-9.1$ to $-0.9$ points and $p = 0.027$. This front end recalls 84.4\% of entities and 89.7\% of relations with an event F1 of 0.912, and most of the drop comes from 32 identity switches over 2,536 decisions.

\subsection{Real-Robot Results, H3}
\label{sec:res-real}

\begin{table}[t]
  \centering
  \caption{Real-robot success on Piper X over paired trials, with Wilson 95\% intervals and exact two-sided McNemar $p$.}
  \label{tab:real}
  \footnotesize
  \setlength{\tabcolsep}{3pt}
  \begin{tabular}{@{}llcccc@{}}
    \toprule
    Task & Skill & $\pi_{0.5}$ & \method & 95\% CI, ours & $p$ \\
    \midrule
    BinFill & Counting & 8/20 & \textbf{17/20} & 64--95 & 0.035 \\
    ButtonUnmask & Permanence & 6/18 & \textbf{17/18} & 74--99 & 0.001 \\
    UndoMine & Authorship, swap & 5/12 & \textbf{11/12} & 65--99 & 0.031 \\
    \bottomrule
  \end{tabular}
\end{table}

On BinFill, GraphGit completes the task in 17 of 20 trials against 8 of 20 for the $\pi_{0.5}$ baseline, never placing too many blocks and stopping on its own in 18 trials, while the baseline overfills in 9 trials, most often when a single block was requested, as summarized with the other tasks in Table~\ref{tab:real}.
On ButtonUnmask the baseline lifts only the middle cup, whereas GraphGit keeps the hidden cube attached to its cup in the graph.
In UndoMine the robot's placement of $X$ is committed with the robot as author, while the person's placement and the swap are committed as environment changes and the in facts follow the boxes.
The world model therefore asks for the block the robot placed, and GraphGit returns $X$ in 11 of 12 trials without a wrong block, against 5 of 12 for the baseline, which returns the person's block in 5 of the 6 swapped trials.
In every failed GraphGit trial the log shows a correct subgoal, and the failure came from low-level execution.

\section{Related Work}
\label{sec:related}

\textbf{Robot agents and memory.}
Language planners ground plans in affordances~\cite{ahn2022saycan} or close the loop with textual feedback~\cite{huang2022innermonologue}, and hierarchical vision-language-action models emit language subtasks for a low-level policy~\cite{belkhale2024rth,shi2025hirobot}.
Generalist policies such as $\pi_0$ and $\pi_{0.5}$~\cite{black2024pi0,black2025pi05} condition on short observation windows, which motivated memory benchmarks such as RoboMME~\cite{dai2026robomme}.
Memory-augmented policies retrieve keyframes~\cite{sridhar2025memer}, maintain spatio-temporal visual memory~\cite{fang2025sam2act}, or adapt memory at test time~\cite{liu2026t2mem}.
These agents keep history and state subgoals as language, keyframes, or latent features, whereas GraphGit keeps typed diffs and states subgoals in the same facts that later observations can confirm.

\textbf{World models for manipulation.}
Image-editing and video models synthesize visual subgoals or future frames for a policy~\cite{black2024susie,du2023unipi,hu2025vpp,feng2025vidar,zhang2026imagewam}, and world action models~\cite{wang2026wam} couple such prediction with action generation through dense point trajectories~\cite{wen2024atm} or visual and geometric deltas~\cite{yan2026deltawam,yuan2026dreamwam}.
Graph world models~\cite{liu2026gwm,yang2026wag,slots2relations2026,yang2025fdsg} model dynamics over object-centric and relational states.
These models predict how the scene will look or evolve, usually conditioned on an action, and compare their predictions with observations through a learned model or not at all.
The world model in GraphGit is conditioned on the task and the history and predicts the next required change in the same typed facts that the memory commits, so its predictions can be checked exactly.

\textbf{Scene graphs for robotics.}
3D scene graphs represent hierarchical spatial and semantic structure for perception and planning~\cite{rosinol2020dsg,hughes2022hydra,gu2024conceptgraphs}.
Later work extends them to changing environments with change-aware graph memories~\cite{kurenkov2023sgm,looper2023deltavsg,jiang2024roboexp,ju2026momagraph,li2026safemem}, functional 4D scene graphs~\cite{zhang2026chronograph}, and provenance-aware world state logs~\cite{li2026tws}.
GraphGit shares this versioned, provenance-aware view of state and uses it as the common currency of memory, prediction, and verification for a manipulation policy.

\section{Conclusion, Limitations, and Future Work}
\label{sec:conclusion}

GraphGit uses scene-graph memory to retain the changes that matter for manipulation.
Its world model expresses the next required change in the same representation, so the system can check the predicted outcome against observations after execution.
The RoboMME and Piper X experiments show the value of this design for manipulation that depends on past events.
With the model and executor fixed, the full change history roughly doubles success compared with a graph snapshot, and on the real robot the full system outperforms a fine-tuned $\pi_{0.5}$ policy on counting, object permanence, and authorship.

\textbf{Limitations.}
Two limitations bound the present results.
First, the simulation results use privileged graph updates read from simulator state.
The camera-only RGB-D front end shows that the representation itself does not depend on this access, since identifier-free renderer masks leave validation success unchanged at 51.7\%, but a learned segmenter lowers it by 4.9 points, mostly through identity switches, so the accuracy of the whole system is bounded by the perception that builds the graph.
Second, GraphGit builds its graph from the scene during execution and does not yet ingest demonstration videos, so the nine RoboMME tasks that present the task through a video are not yet evaluated and the results cover only the seven non-video tasks.

\textbf{Future work.}
We will train the segmenter and tracker for persistent identities under occlusion and close the gap to privileged updates, build 4D scene graphs from demonstration videos to cover the remaining RoboMME tasks, and compare commit-log checking with learned verifiers of equal compute on injected object drops and displacements.

\clearpage
\bibliographystyle{plainnat}
\bibliography{references}

\end{document}